\documentclass[11pt]{article}
\usepackage[margin=1in]{geometry}
\usepackage[T1]{fontenc}
\usepackage{lmodern}
\usepackage{microtype}
\usepackage{amsmath,amssymb,amsthm}
\usepackage{bm}
\usepackage{graphicx}
\usepackage{booktabs}
\usepackage{longtable}
\usepackage{multirow}
\usepackage[numbers,sort&compress]{natbib}
\usepackage{xcolor}
\usepackage[colorlinks=true,linkcolor=blue!50!black,citecolor=blue!50!black,urlcolor=blue!50!black]{hyperref}
\usepackage{caption}
\newtheorem{proposition}{Proposition}
\newtheorem{corollary}{Corollary}
\theoremstyle{definition}
\newtheorem{definition}{Definition}
\theoremstyle{remark}
\newtheorem{remark}{Remark}

\newcommand{\R}{\mathbb{R}}
\newcommand{\va}{\bm{\alpha}}
\newcommand{\vmu}{\bm{\mu}}
\newcommand{\vy}{\mathbf{y}}
\newcommand{\vp}{\mathbf{p}}
\newcommand{\vg}{\mathbf{g}}
\newcommand{\one}{\mathbf{1}}

\title{Variance Versus Relevance in Class Activation Maps}
\author{%
  Ahmet Haydar Ornek$^{1}$ \quad Ahmet Emin Yetkin$^{1}$ \quad Murat Ceylan$^{2}$\\[4pt]
  {\normalsize $^{1}$Huawei T\"urkiye R\&D Center}\\
  {\normalsize $^{2}$Department of Electrical and Electronics Engineering, Konya Technical University}\\[2pt]
  {\normalsize\texttt{ahmet.emin.yetkin@huawei.com}}
}
\date{}

\begin{document}
\maketitle

\begin{abstract}
Class activation maps derived from the leading principal component of a convolutional feature map are often
interpreted as indicating the location of the object, although no class information is involved in their construction.
In this study, the conditions under which this interpretation is justified are examined. It is shown that the pre-ReLU
Grad-CAM map can be decomposed exactly into a sum of the principal components of the activations, each weighted by its
projection onto the class gradient. Within this decomposition, the leading component is selected by variance alone,
whereas the contribution of each component to Grad-CAM is determined by its relevance to the class; the two maps are
therefore expected to agree only when the most variable component is also the most relevant one. This condition is
formalized in an idealized two-source model and verified on synthetic data. Experiments conducted on Pascal VOC 2007 and
MS COCO 2017 with four ImageNet-pretrained CNNs indicate that the condition is satisfied for approximately three quarters
of the VOC pairs and half of the COCO pairs. On VOC, the pointing accuracy of the variance-based map decreases from
84--87\% to 34--38\% when the condition is violated. In addition, centering before the ReLU is shown to be equivalent to
thresholding the map at its spatial mean, by which energy-based and box-based localization metrics are shifted in
opposite directions.
\end{abstract}

\section{Introduction}
\label{sec:intro}

Class activation maps (CAMs) highlight the image regions that a convolutional network relies on, by combining the
feature maps of a late layer with one weight per channel~\cite{zhou2016cam}. Gradient-based variants such as
Grad-CAM~\cite{selvaraju2017gradcam} and Grad-CAM++~\cite{chattopadhay2018gradcampp} derive these weights from the
gradient of a class score. A second line of work summarizes the feature map with a matrix decomposition instead.
EigenCAM projects the activations onto their first principal component~\cite{muhammad2020eigencam}. HayCAM reduces the
filters of the last layer by principal component analysis~\cite{ornek2022haycam}; HayCAM+ removes the need to choose the
number of components and the use of the fully connected layer~\cite{ornek2024haycamplus}; HayCAMJ keeps a single
principal-component filter, with a focus on small objects~\cite{ornek2024haycamj}. Kernel~\cite{karmani2024kpcacam} and
Gram--Schmidt~\cite{safavigerdini2025gfrcam} variants extend the idea. These maps are inexpensive and, when no gradient
is used, independent of the classifier's prediction, which is useful when the prediction itself is in question.

A class-agnostic map answers a slightly different question from a class-specific one. It shows where the
\emph{dominant} variation of the feature map lies, while a gradient-weighted map shows where the evidence for a
\emph{given class} lies. When an image contains one salient object of interest, the two plausibly coincide. When the
scene holds several objects, the dominant variation may belong to something else. This paper asks how often and why
the two views agree, and what that implies for comparisons between methods.

Our analysis rests on an elementary identity (Section~\ref{sec:decomp}). The pre-ReLU Grad-CAM map equals a constant
plus a sum over the principal components of the activations, where each component is weighted by its projection on the
class gradient. The component used by HayCAMJ is the first term in variance order; Grad-CAM weights all terms by
relevance. The identity yields three practical tools: (i) the \emph{class energy} of each component, which measures its
share of Grad-CAM's spatial variance; (ii) an exact link, $\rho^2$, between the pre-ReLU HayCAMJ and Grad-CAM maps; and
(iii) an explanation of what centering before the ReLU does to a map.

\paragraph{Contributions.}
\begin{itemize}
  \item We write the pre-ReLU Grad-CAM map as a relevance-weighted sum of activation principal components
        (Proposition~\ref{prop:decomp}) and show that the squared correlation between the pre-ReLU HayCAMJ and Grad-CAM
        maps equals the class-energy share of the dominant component (Corollary~\ref{cor:corr}).
  \item In an idealized two-source model we state when the dominant component selects the target
        (Proposition~\ref{prop:twosource}) and confirm the predicted boundary in a synthetic study (Section~\ref{sec:synth}).
  \item On VOC 2007 and COCO 2017 with four frozen ImageNet backbones, we show that alignment between the dominant
        and the most class-relevant component accounts for a large share of HayCAMJ's per-image success, also among
        correctly recognized pairs, and we separate the effect of component choice from that of sign orientation
        (Sections~\ref{sec:alignment}--\ref{sec:sign}).
  \item We show that centering a map before the ReLU is equivalent to thresholding it at its spatial mean, state when
        this holds, and quantify the resulting trade-off between energy-based and box-based metrics
        (Section~\ref{sec:centering}).
\end{itemize}
We do not propose a new attribution method. The variants we introduce (CE-PC, CE-$\tau$) serve only as probes of the
decomposition.

\section{Related work}
\label{sec:related}

\paragraph{Class activation maps.}
CAM weights the last-layer feature maps with the classifier weights of a global-average-pooling
network~\cite{zhou2016cam}. Grad-CAM generalizes this to arbitrary architectures by using spatially averaged
gradients~\cite{selvaraju2017gradcam}; Grad-CAM++ uses higher-order gradient terms~\cite{chattopadhay2018gradcampp};
Score-CAM replaces gradients with the change in class score when the input is masked by each feature
map~\cite{wang2020scorecam}. Many of these methods are collected in a widely used open-source
library~\cite{gildenblat2021pytorchgradcam}.

\paragraph{Decomposition-based maps.}
EigenCAM uses the first principal component of the activations and needs neither gradients nor class
scores~\cite{muhammad2020eigencam}. The HayCAM family applies dimension reduction to the filters of the last
convolutional layer to obtain more focused maps: HayCAM~\cite{ornek2022haycam} and HayCAM+~\cite{ornek2024haycamplus}
were developed on face-mask images, HayCAMJ~\cite{ornek2024haycamj} keeps a single principal-component filter and
targets small objects, and a separate study compares HayCAM and EigenCAM across object scales~\cite{ornek2024scales}.
KPCA-CAM replaces PCA by kernel PCA to capture non-linear structure~\cite{karmani2024kpcacam}, and GFR-CAM extracts a
hierarchy of orthogonal components with Gram--Schmidt orthogonalization~\cite{safavigerdini2025gfrcam}. Several methods
combine decompositions with gradients: the open-source library above includes EigenGradCAM, the first principal
component of activations multiplied by gradients~\cite{gildenblat2021pytorchgradcam}; DecomCAM decomposes
class-discriminative maps into orthogonal sub-saliency maps and integrates them according to their contribution to the
target~\cite{yang2024decomcam}; SVD-Grad-CAM filters the gradients through a low-rank decomposition before computing
channel weights~\cite{thota2024svdgradcam}. Our CE-PC and CE-$\tau$ probes are close in spirit to these gradient-aware
decompositions; we use them only to test the decomposition, not as proposed methods.

\paragraph{Evaluation.}
We follow the ground-truth-known protocol of weakly supervised object localization and its threshold-free box
accuracy~\cite{choe2020wsol,choe2023wsol}, the pointing game~\cite{zhang2018excitation}, the energy-based pointing
measure~\cite{wang2020scorecam}, and insertion/deletion curves~\cite{petsiuk2018rise}. Sanity checks for saliency
methods~\cite{adebayo2018sanity} remind us that a visually plausible map need not reflect the model; our analysis
complements such checks by relating two families of maps analytically.

\paragraph{Concurrent work.}
A concurrent study~\cite{concurrent2026pcamaps} examines how configuration choices, including centering, the sign
rule, the number of components and the feature scale, affect class-agnostic PCA maps across seven backbones, and finds
that these choices can change the ranking of methods. Our perspective is complementary: we relate class-agnostic maps to
gradient-weighted ones and explain their per-image behaviour through the class alignment of the dominant component.

\section{A relevance decomposition of Grad-CAM}
\label{sec:decomp}

\paragraph{Notation.}
Let $A \in \R^{C\times h\times w}$ be the activations of the chosen layer and $N = hw$. Stack the channel vectors of
all spatial positions into $X \in \R^{N\times C}$, let $\vmu \in \R^{C}$ be the mean row and $X_c = X - \one\vmu^\top$.
Write the thin singular value decomposition $X_c = \sum_{j} s_j \mathbf{u}_j \vp_j^\top$ with $s_1 \ge s_2 \ge \dots$,
and define the component maps $\vy_j = s_j \mathbf{u}_j \in \R^{N}$. The $\vy_j$ are mutually orthogonal and have zero
spatial mean; the loadings $\vp_j$ are orthonormal. For a target class with score $S$, let $\va \in \R^{C}$ hold the
Grad-CAM weights $\alpha_c = \frac{1}{N}\sum_{n} \partial S / \partial A_{c,n}$. All statements in this section concern
maps \emph{before} the ReLU, except where the ReLU is treated explicitly.

\begin{proposition}[Relevance decomposition]
\label{prop:decomp}
The pre-ReLU Grad-CAM map $\vg = X\va$ satisfies
\begin{equation}
  \vg \;=\; (\va^\top\vmu)\,\one \;+\; \sum_{j} c_j\,\vy_j, \qquad c_j = \vp_j^\top \va .
  \label{eq:decomp}
\end{equation}
\end{proposition}
\begin{proof}
$X = \one\vmu^\top + \sum_j \vy_j \vp_j^\top$; multiply by $\va$.
\end{proof}

\begin{definition}[Class energy]
The class energy of component $j$ is $e_j = c_j^2 \lVert \vy_j \rVert^2 = c_j^2 s_j^2$. Because the $\vy_j$ are
orthogonal with zero mean, $\sum_j e_j = \lVert \vg - \bar g\,\one \rVert^2$, so $e_j / \sum_k e_k$ is the share of
Grad-CAM's spatial variance contributed by component $j$.
\end{definition}

Equation~\eqref{eq:decomp} places the two families of maps side by side. EigenCAM uses the leading singular vector of
the \emph{uncentered} $X$; HayCAMJ uses $\vy_1$, the component with the largest variance $s_1^2$. Grad-CAM keeps every
component and weights it by its relevance $c_j$. The class-agnostic maps therefore order components by variance, and
Grad-CAM orders their contributions by class energy $e_j$, which combines variance with relevance.

\begin{corollary}[HayCAMJ and Grad-CAM]
\label{cor:corr}
The squared Pearson correlation between the pre-ReLU HayCAMJ map $\vy_1$ and the pre-ReLU Grad-CAM map $\vg$ is
\begin{equation}
  \rho^2 \;=\; \operatorname{corr}(\vy_1,\vg)^2 \;=\; \frac{e_1}{\sum_k e_k}.
\end{equation}
\end{corollary}
\begin{proof}
By orthogonality and zero mean, $\operatorname{cov}(\vy_1,\vg) = c_1\lVert\vy_1\rVert^2/N$,
$\operatorname{var}(\vy_1) = \lVert\vy_1\rVert^2/N$ and $\operatorname{var}(\vg) = \sum_k e_k/N$.
\end{proof}

We call a pair (image, class) \emph{aligned} when the component with the largest variance is also the component with the
largest class energy, i.e.\ $\arg\max_j e_j = 1$.

\begin{remark}[Sign]
\label{rem:sign}
Alignment and $\rho^2$ depend only on $c_1^2$ and are therefore invariant to the sign of $\vy_1$. The displayed HayCAMJ
map, $\operatorname{ReLU}(\pm\vy_1)$, additionally depends on how the arbitrary sign of the component is fixed: if the
chosen orientation disagrees with $\operatorname{sign}(c_1)$, the ReLU keeps the spatial complement of the class-relevant
pattern even on an aligned pair. In the class-energy view each term $c_j\vy_j$ carries its own sign, so the ambiguity
disappears whenever a gradient is available. Section~\ref{sec:sign} measures how often the two orientations disagree.
\end{remark}

\paragraph{When does the dominant component select the target?}
Consider an idealized model with two sources: a target with spatial profile $\mathbf{m}_t \in \R^N$ that activates a set
of channels with loading vector $\mathbf{u}$, and another source (a second object or background structure) with profile
$\mathbf{m}_d$ and loadings $\mathbf{v}$, so that $X = \mathbf{m}_t\mathbf{u}^\top + \mathbf{m}_d\mathbf{v}^\top$.

\begin{proposition}[Two-source model]
\label{prop:twosource}
Assume $\mathbf{u}$ and $\mathbf{v}$ have disjoint supports and the centered profiles are uncorrelated. Then the
principal directions are $\mathbf{u}/\lVert\mathbf{u}\rVert$ and $\mathbf{v}/\lVert\mathbf{v}\rVert$ with variances
$\lVert\mathbf{u}\rVert^2 \operatorname{var}(\mathbf{m}_t)$ and $\lVert\mathbf{v}\rVert^2 \operatorname{var}(\mathbf{m}_d)$,
and the dominant component is the target if and only if
\begin{equation}
  \lVert\mathbf{u}\rVert^2 \operatorname{var}(\mathbf{m}_t) \;>\; \lVert\mathbf{v}\rVert^2 \operatorname{var}(\mathbf{m}_d).
  \label{eq:twosource}
\end{equation}
\end{proposition}
\begin{proof}
The covariance of $X$ is $\operatorname{var}(\mathbf{m}_t)\mathbf{u}\mathbf{u}^\top + \operatorname{var}(\mathbf{m}_d)\mathbf{v}\mathbf{v}^\top$,
whose eigenvectors are the two normalized loading vectors since they are orthogonal.
\end{proof}

For a binary profile covering a fraction $a$ of the image, $\operatorname{var}(\mathbf{m}) = a(1-a)$. A small target
therefore needs either many responsive channels or strong activations to dominate a larger structure. The
uncorrelatedness assumption is an idealization: two non-overlapping binary masks have covariance $-a_t a_d$, which mixes
the two principal directions, so Equation~\eqref{eq:twosource} is an approximation that is most accurate when
$a_t a_d$ is small. Class relevance enters only through $\va$: if the gradient favours the target channels, the target
term receives a large $c_j$ in Equation~\eqref{eq:decomp} regardless of which term has the larger variance. Real feature
maps contain many sources and noise, so the proposition describes a mechanism rather than an exact boundary.

\paragraph{What centering does.}
Grad-CAM is usually displayed as $\operatorname{norm}(\operatorname{ReLU}(\vg))$ with min--max normalization. Writing
$\vg = b\,\one + \mathbf{z}$ with $b = \va^\top\vmu$ and $\mathbf{z} = \sum_j c_j\vy_j$ (zero mean), removing the
constant before the ReLU gives $\operatorname{norm}(\operatorname{ReLU}(\mathbf{z}))$. Min--max normalization removes any
offset, so the only effect of $b$ is where the ReLU cuts $\mathbf{z}$: the uncentered map cuts it at $-b$, the centered
map at $0$, its spatial mean. Centering before the ReLU is thus a threshold at the mean. Two conditions determine its
effect relative to the uncentered map. If $\max_n g_n > 0$, both maps are non-degenerate and share their maximum, so
pointing accuracy is unchanged. If in addition $b > 0$, centering raises the cut, sets the below-mean region of the map to
zero and lowers all other normalized values, which concentrates energy and shrinks the boxes obtained at any fixed
threshold; if $b < 0$, the effect is reversed. Every map built from centered principal components, including HayCAMJ,
carries the mean threshold by construction. Section~\ref{sec:centering} reports how often each regime occurs.

\section{Synthetic study}
\label{sec:synth}

We generate activations with known ground truth. An image of $224\times224$ pixels contains an elliptical target and an
elliptical distractor; the masks are average-pooled by a factor of 16 to a $14\times14$ feature grid. Of $C=512$
channels, 64 respond to the target with gain $g_t=1$, 64 to the distractor with gain $g_d$, and all carry Gaussian noise
($\sigma=0.3$) before a ReLU. Class gradients are positive on target channels, slightly negative on average on
distractor channels and close to zero elsewhere. We fix the distractor at 25\% of the image, vary the target area from
0.4\% to 30\% (10 log-spaced values) and $g_d$ from 0 to 2 (step 0.25), and draw 40 samples per cell. All distributions
and placement rules are listed in Appendix~\ref{app:repro}.

\begin{figure}[t]
  \centering
  \includegraphics[width=\linewidth]{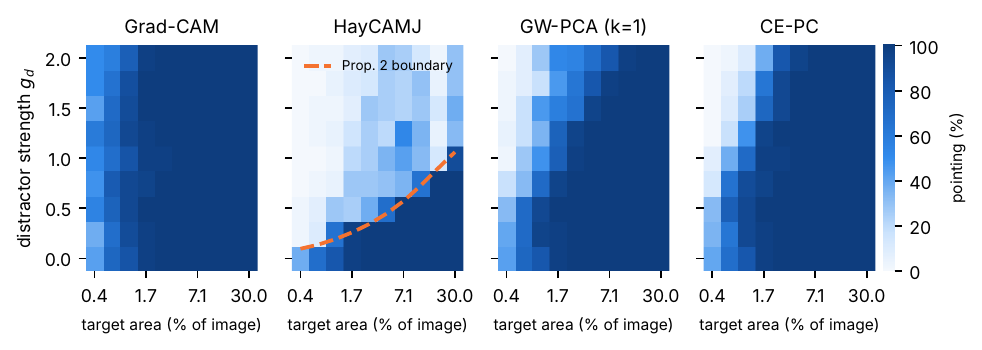}
  \caption{Synthetic phase diagram: pointing accuracy as a function of target area and distractor strength. The dashed
  line is the boundary predicted by Proposition~\ref{prop:twosource}, computed from the variances of the pooled masks.
  GW-PCA ($k{=}1$) and CE-PC are defined in Section~\ref{sec:setup}.}
  \label{fig:phase}
\end{figure}

Figure~\ref{fig:phase} shows the result. HayCAMJ succeeds below the predicted boundary (mean pointing 94.3\% in cells with
$g_d$ below 0.8 times the boundary value) and drops sharply above it (16.9\% in cells with $g_d$ above 1.25 times the
boundary value); for $g_d \ge 1.25$ it never exceeds 52.5\% in any cell. Maps that use the class gradient are largely
unaffected by the distractor: Grad-CAM reaches at least 97.5\% in every cell with a target of 1.7\% of the image or more.
All maps degrade for the smallest targets, where the pooled target covers only a fraction of one feature cell.

\section{Experimental setup}
\label{sec:setup}

\paragraph{Data.}
We use the Pascal VOC 2007 test set~\cite{everingham2010voc} and the MS COCO 2017 validation set~\cite{lin2014coco}.
An evaluation pair is an (image, class) such that the image contains exactly one instance of the class (non-difficult
in VOC, non-crowd in COCO), with a box of at least $12\times12$ pixels. Since we use ImageNet classifiers without
fine-tuning, we map each VOC or COCO class to a set of ImageNet-1k labels~\cite{russakovsky2015imagenet} (for example,
\emph{dog} to the 118 dog breeds); the mapping is ours and is listed in Appendix~\ref{app:mapping}. Classes without a
counterpart, such as \emph{person}, are omitted as targets, which leaves 19 VOC and 48 of the 80 COCO classes. The target
score is the log-sum-exp of the logits in the class's set. All evaluations are ground-truth-known: the map is computed
for the annotated class. Size bins follow the COCO thresholds of $32^2$ and $96^2$ pixels. Table~\ref{tab:datasets}
summarizes the pairs.

\begin{table}[t]
\centering
\small
\caption{Evaluation pairs. A pair is an (image, class) with exactly one non-crowd, non-difficult instance of the class in the image; size bins follow the COCO area thresholds ($32^2$ and $96^2$ pixels in the original image). Top-1: share of pairs whose ImageNet top-1 prediction (ResNet-50) falls inside the class's ImageNet label set.}
\label{tab:datasets}
\setlength{\tabcolsep}{4pt}
\begin{tabular}{lrrrrrrr}
\toprule
Dataset & classes & images & small & medium & large & pairs & top-1 (\%) \\
\midrule
VOC 2007 & 19 & 3206 & 36 & 476 & 2972 & 3484 & 49.9 \\
COCO 2017 & 48 & 3041 & 602 & 1331 & 2937 & 4870 & 21.8 \\
\bottomrule
\end{tabular}
\end{table}

\paragraph{Models.}
We use the torchvision~\cite{paszke2019pytorch} \texttt{IMAGENET1K\_V1} weights of ResNet-18, ResNet-34,
ResNet-50~\cite{he2016resnet} and MobileNetV2~\cite{sandler2018mobilenetv2}, with ResNet-50 as the main model. Images are
resized to $448\times448$, which gives a $14\times14$ map at the last convolutional block (\texttt{layer4} for ResNets,
the last \texttt{features} block for MobileNetV2). No model is fine-tuned.

\paragraph{Maps.}
\emph{Grad-CAM} and \emph{Grad-CAM++} follow their standard definitions (Grad-CAM++ in the closed form used by the
open-source library~\cite{gildenblat2021pytorchgradcam}). \emph{EigenCAM} projects the uncentered activations on their
first right singular vector, oriented so that the map has a positive sum. \emph{HayCAMJ} is the first principal component
of the centered activations, with channels as variables and spatial positions as samples; it has no hyperparameter.
Because the sign of a principal component is arbitrary, we orient it so that it correlates positively with the
channel-mean activation map; this is our convention and may differ from the original implementation. \emph{GW-PCA ($k$)}
applies the same PCA to gradient-weighted activations $\alpha_c A_c$, orients each of the first $k$ component maps to
correlate positively with the channel mean of the weighted activations (which is proportional to the pre-ReLU Grad-CAM
map), and sums them with their singular-value scaling $\vy_j = s_j\mathbf{u}_j$. GW-PCA ($k{=}1$) is close in spirit to
EigenGradCAM~\cite{gildenblat2021pytorchgradcam}. GW-PCA ($k{=}5$) uses several components as HayCAM does, but it is
\emph{not} the original HayCAM, which combines components with classifier weights and selects the number of components
for the problem at hand~\cite{ornek2022haycam}; its results should not be read as results of HayCAM. Two probes of the
decomposition complete the set: \emph{CE-PC} keeps the single term $c_j\vy_j$ with the largest class energy, and
\emph{CE-$\tau$} keeps the fewest terms that carry a fraction $\tau$ of the class energy. \emph{Centered Grad-CAM}
removes the constant term of Equation~\eqref{eq:decomp}. Every map is passed through a ReLU, upsampled bilinearly to
$448\times448$ and min--max normalized.

\paragraph{Metrics.}
\emph{Pointing} counts a hit when the maximum of the map falls inside the box~\cite{zhang2018excitation} (no tolerance).
\emph{Energy} is the share of the map's total mass inside the box~\cite{wang2020scorecam}. For box metrics we threshold the
map at $\tau \in \{0.05, 0.10, \dots, 0.95\}$ and take the box of the largest connected component; for speed, boxes are
extracted from the map downsampled to $224\times224$ and scaled back. We report MaxBoxAccV2, the mean over IoU criteria
$\{0.3, 0.5, 0.7\}$ of the best box accuracy over $\tau$~\cite{choe2023wsol}, and the mean IoU at the fixed threshold
$\tau=0.5$. \emph{Insertion}~\cite{petsiuk2018rise} starts from a blurred copy of the image (Gaussian kernel of 51 pixels,
$\sigma=15$) and restores pixels in order of map value; \emph{deletion} starts from the image and replaces pixels with the
ImageNet mean colour. Both use 20 steps and integrate the summed softmax probability of the class's label set; they are
computed for ResNet-50 on a subset balanced over size bins (300 COCO and 236 VOC pairs, as VOC has only 36 small
objects). We report 95\% bootstrap intervals over pairs (500 resamples) for every metric (Appendix~\ref{app:ci}).

\section{Results}
\label{sec:results}

\subsection{Class alignment explains when the dominant component works}
\label{sec:alignment}

\begin{table*}[t]
\centering
\small
\caption{Class alignment of the dominant component. \emph{Aligned}: the top-variance component (the one HayCAMJ uses) is also the component with the largest class energy. $\rho^2$: mean share of Grad-CAM's spatial variance carried by the top-variance component, equal to the squared correlation between the HayCAMJ and Grad-CAM maps (Corollary~\ref{cor:corr}). Pointing accuracy is split by alignment; the same split is shown for Grad-CAM as a control for image difficulty.}
\label{tab:alignment}
\setlength{\tabcolsep}{4pt}
\begin{tabular}{llcccccccc}
\toprule
 & & & & \multicolumn{3}{c}{HayCAMJ pointing (\%)} & \multicolumn{3}{c}{Grad-CAM pointing (\%)} \\
\cmidrule(lr){5-7}\cmidrule(lr){8-10}
Dataset & Backbone & aligned (\%) & $\rho^2$ (\%) & aligned & misaligned & gap & aligned & misaligned & gap \\
\midrule
VOC 2007 & ResNet-18 & 75.2 & 58.2 & 86.8 & 38.4 & 48.4 & 91.1 & 72.5 & 18.7 \\
 & ResNet-34 & 75.9 & 60.2 & 86.9 & 35.1 & 51.8 & 91.9 & 78.4 & 13.5 \\
 & ResNet-50 & 72.8 & 56.9 & 84.2 & 34.4 & 49.8 & 89.7 & 75.2 & 14.5 \\
 & MobileNetV2 & 76.9 & 60.0 & 85.6 & 36.5 & 49.0 & 87.8 & 69.1 & 18.7 \\
\midrule
COCO 2017 & ResNet-18 & 54.2 & 39.5 & 53.4 & 20.9 & 32.6 & 61.4 & 46.8 & 14.6 \\
 & ResNet-34 & 55.2 & 40.6 & 54.5 & 20.0 & 34.4 & 65.3 & 50.9 & 14.4 \\
 & ResNet-50 & 52.3 & 38.1 & 51.7 & 20.0 & 31.7 & 63.7 & 51.3 & 12.5 \\
 & MobileNetV2 & 56.1 & 41.0 & 52.8 & 17.1 & 35.7 & 59.8 & 43.2 & 16.6 \\
\bottomrule
\end{tabular}
\end{table*}

Table~\ref{tab:alignment} splits every pair by whether its dominant component is also its most class-relevant
component. Alignment is more frequent on VOC (72.8--76.9\% across backbones) than on COCO (52.3--56.1\%). On aligned pairs
HayCAMJ reaches 84.2--86.9\% pointing accuracy on VOC and 51.7--54.5\% on COCO; on misaligned pairs it falls to
34.4--38.4\% and 17.1--20.9\%. Misaligned pairs are also harder for Grad-CAM, but its gap is much smaller (13.5--18.7
points on VOC and 12.5--16.6 on COCO, against 48.4--51.8 and 31.7--35.7 for HayCAMJ). The pattern is the same for all
four backbones.

\begin{table}[t]
\centering
\footnotesize
\caption{Alignment analysis split by whether the ResNet-50 top-1 prediction falls inside the target class's ImageNet label set (\emph{correct}) or not. The other three backbones give the same pattern (ranges in the text).}
\label{tab:top1}
\setlength{\tabcolsep}{4pt}
\begin{tabular}{llrccccc}
\toprule
 & & & & \multicolumn{2}{c}{HayCAMJ pointing (\%)} & \multicolumn{2}{c}{Grad-CAM pointing (\%)} \\
\cmidrule(lr){5-6}\cmidrule(lr){7-8}
Dataset & top-1 & $n$ & aligned (\%) & aligned & misaligned & aligned & misaligned \\
\midrule
VOC 2007 & correct & 1740 & 88.6 & 90.8 & 51.0 & 94.2 & 91.4 \\
 & incorrect & 1744 & 56.9 & 73.9 & 30.0 & 82.8 & 71.0 \\
\midrule
COCO 2017 & correct & 1061 & 79.4 & 76.0 & 34.2 & 84.3 & 78.5 \\
 & incorrect & 3809 & 44.7 & 39.8 & 18.5 & 53.6 & 48.4 \\
\bottomrule
\end{tabular}
\end{table}

\paragraph{Recognition and alignment.}
With a frozen ImageNet classifier, many pairs are not recognized: the top-1 prediction falls inside the target set for
49.9\% of VOC and 21.8\% of COCO pairs (Table~\ref{tab:datasets}). Table~\ref{tab:top1} therefore repeats the analysis
separately for recognized and unrecognized pairs. Alignment is strongly associated with recognition: across backbones,
88.6--89.6\% (VOC) and 79.4--84.1\% (COCO) of recognized pairs are aligned, against 56.9--64.9\% and 44.7--48.9\% of
unrecognized pairs. Much of the difference in alignment between VOC and COCO is thus explained by the lower recognition
rate on COCO, rather than by scene clutter alone. The main effect, however, holds within both groups. Among recognized
pairs, Grad-CAM changes little with alignment (gaps of 2.8--6.3 points on VOC and 2.9--6.9 on COCO), whereas HayCAMJ
loses 31.5--39.8 and 33.6--41.8 points on misaligned pairs. Among unrecognized pairs, the HayCAMJ gap is 42.6--45.4 and
21.2--25.3 points.

\begin{figure}[t]
  \centering
  \includegraphics[width=\linewidth]{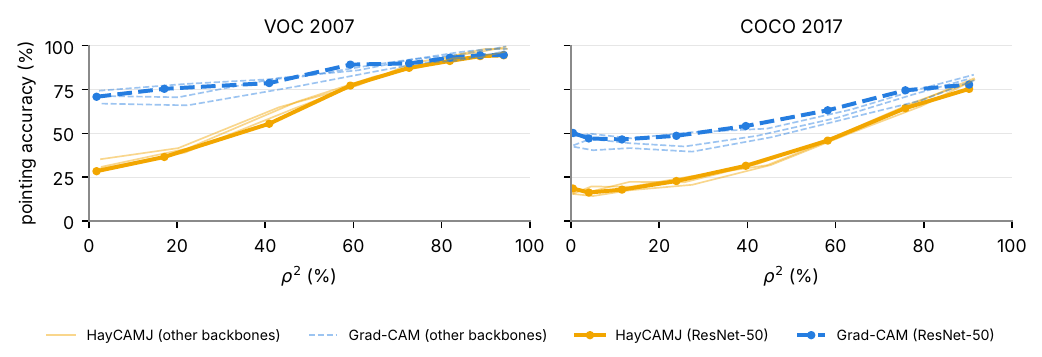}
  \caption{Pointing accuracy against $\rho^2$, the share of Grad-CAM's spatial variance carried by the dominant component
  (equivalently, the squared correlation between the pre-ReLU HayCAMJ and Grad-CAM maps). Pairs are grouped into octiles
  of $\rho^2$; points are plotted at the octile medians. Thick lines: ResNet-50; thin lines: the other three backbones.}
  \label{fig:alignment}
\end{figure}

Figure~\ref{fig:alignment} shows the same effect as a continuous relation. With ResNet-50, HayCAMJ's pointing accuracy
rises from 28.4\% in the lowest octile of $\rho^2$ to 94.5\% in the highest on VOC, and from 18.6\% to 75.4\% on COCO,
where it approaches Grad-CAM. The mean $\rho^2$ is 56.9--60.2\% on VOC and 38.1--41.0\% on COCO. In other words, the
per-image quality of the class-agnostic map is largely predicted by how much of the class-relevant variation its single
component carries.

\begin{figure}[t]
  \centering
  \includegraphics[width=\linewidth]{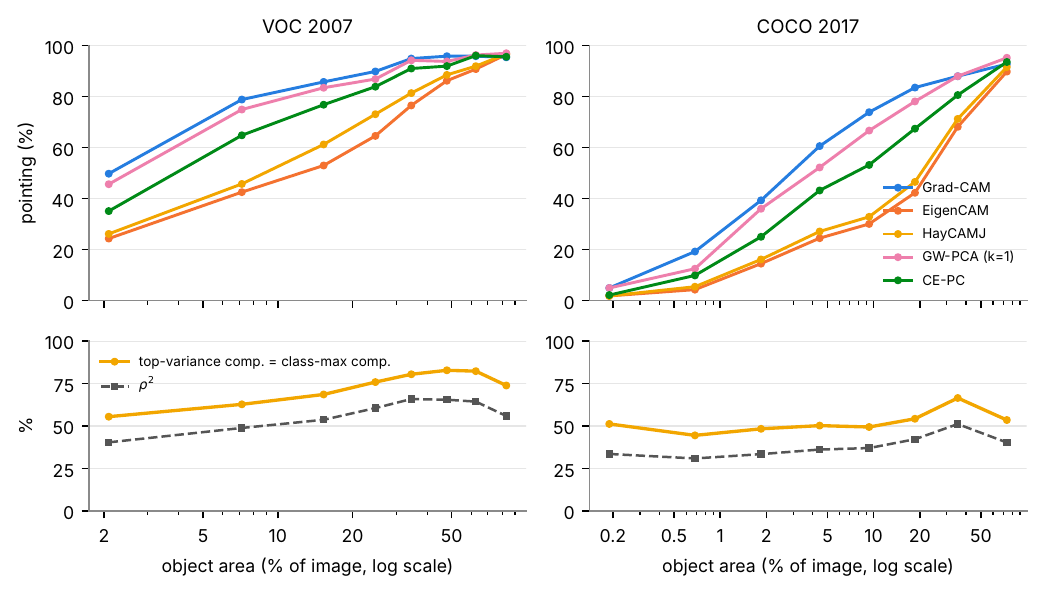}
  \caption{Top: pointing accuracy against object area (ResNet-50; pairs grouped into octiles of area). Bottom: share of
  aligned pairs and mean $\rho^2$ against object area.}
  \label{fig:area}
\end{figure}

Figure~\ref{fig:area} relates alignment to object size. On VOC, the share of aligned pairs generally grows with the
area of the object, and the gap between class-agnostic and class-aware maps closes for the largest objects. On COCO,
alignment varies less systematically with size.

\subsection{Sign orientation}
\label{sec:sign}

\begin{table}[t]
\centering
\footnotesize
\caption{Sign orientation on aligned pairs. On an aligned pair, HayCAMJ and CE-PC use the same component and differ only in its orientation (channel-mean convention vs.\ $\operatorname{sign}(c_1)$); identical post-ReLU maps indicate agreement. $n_{\mathrm{flip}}$: aligned pairs where the two orientations disagree.}
\label{tab:sign}
\setlength{\tabcolsep}{4pt}
\begin{tabular}{llccccc}
\toprule
 & & sign & & \multicolumn{2}{c}{HayCAMJ pointing (\%)} & Grad-CAM \\
\cmidrule(lr){5-6}
Dataset & Backbone & agreement (\%) & $n_{\mathrm{flip}}$ & agree & flipped & agree \\
\midrule
VOC 2007 & ResNet-18 & 98.5 & 38 & 88.0 & 7.9 & 91.4 \\
 & ResNet-34 & 98.7 & 34 & 87.7 & 23.5 & 92.2 \\
 & ResNet-50 & 98.5 & 37 & 85.2 & 13.5 & 90.1 \\
 & MobileNetV2 & 98.8 & 31 & 86.5 & 6.5 & 88.1 \\
\midrule
COCO 2017 & ResNet-18 & 93.3 & 178 & 56.5 & 11.2 & 63.4 \\
 & ResNet-34 & 94.1 & 159 & 57.1 & 13.2 & 67.3 \\
 & ResNet-50 & 93.5 & 165 & 54.3 & 15.2 & 65.5 \\
 & MobileNetV2 & 94.6 & 148 & 55.2 & 10.8 & 61.2 \\
\bottomrule
\end{tabular}
\end{table}

Remark~\ref{rem:sign} raises the possibility that some HayCAMJ failures on aligned pairs come from the orientation of
the component rather than from its choice. On an aligned pair, HayCAMJ and CE-PC use the same component and differ only
in how it is oriented, so the two post-ReLU maps are identical (up to numerical precision) exactly when the orientations agree.
Table~\ref{tab:sign} shows that the channel-mean convention agrees with $\operatorname{sign}(c_1)$ on 98.5--98.8\% of
aligned VOC pairs and 93.3--94.6\% of aligned COCO pairs. Where they disagree (31--38 VOC and 148--178 COCO pairs per
backbone), HayCAMJ's pointing accuracy drops to 6.5--23.5\% and 10.8--15.2\%, as expected for a map that keeps the
complement of the relevant pattern. On aligned pairs with agreeing orientation, the remaining gap to Grad-CAM is
1.6--4.9 points on VOC and 6.0--11.2 points on COCO; it reflects the contribution of the other components in
Equation~\eqref{eq:decomp}. Sign flips are therefore a secondary effect next to component misalignment, but not a
negligible one in cluttered scenes.

\subsection{Overall comparison}
\label{sec:overall}

\begin{table*}[t]
\centering
\scriptsize
\caption{Localization and faithfulness with an ImageNet-pretrained ResNet-50 (no fine-tuning), all object sizes. Point.: pointing accuracy; Energy: share of map energy inside the box; MBA-V2: MaxBoxAccV2~\cite{choe2023wsol}; mIoU: mean IoU at a fixed threshold of 0.5; Ins./Del.: insertion/deletion AUC~\cite{petsiuk2018rise} on 236 (VOC) and 300 (COCO) size-stratified pairs. All values in \%. Half-widths of 95\% bootstrap intervals are at most 1.6/1.5 points for pointing and 1.1/1.1 for energy (VOC/COCO). All maps are our implementations under one protocol (Section~\ref{sec:setup}); rows below the rule are analysis variants, not original published methods. Best value per column in bold.}
\label{tab:main}
\setlength{\tabcolsep}{2.0pt}
\begin{tabular}{lcccccccccccc}
\toprule
 & \multicolumn{6}{c}{VOC 2007} & \multicolumn{6}{c}{COCO 2017} \\
\cmidrule(lr){2-7}\cmidrule(lr){8-13}
Method & Point. $\uparrow$ & Energy $\uparrow$ & MBA-V2 $\uparrow$ & mIoU $\uparrow$ & Ins. $\uparrow$ & Del. $\downarrow$ & Point. $\uparrow$ & Energy $\uparrow$ & MBA-V2 $\uparrow$ & mIoU $\uparrow$ & Ins. $\uparrow$ & Del. $\downarrow$ \\
\midrule
Grad-CAM & \textbf{85.8} & 55.4 & 53.6 & 42.4 & \textbf{14.9} & \textbf{3.1} & \textbf{57.8} & 30.4 & \textbf{26.6} & 26.3 & \textbf{8.6} & \textbf{1.5} \\
Grad-CAM++ & 83.1 & 51.6 & \textbf{53.9} & \textbf{46.4} & 13.4 & \textbf{3.1} & 53.7 & 26.6 & 25.6 & \textbf{26.4} & 7.6 & 1.6 \\
EigenCAM & 66.8 & 47.3 & 44.8 & 40.7 & 12.1 & 3.7 & 34.4 & 23.6 & 18.1 & 19.4 & 6.9 & 2.0 \\
HayCAMJ & 70.6 & 62.6 & 45.8 & 26.0 & 12.4 & 3.9 & 36.6 & 30.9 & 18.4 & 14.1 & 6.9 & 2.0 \\
\midrule
GW-PCA ($k{=}5$) & 81.4 & 65.6 & 45.3 & 26.4 & 13.8 & 3.3 & 53.7 & 37.3 & 22.1 & 20.1 & 7.7 & 1.7 \\
GW-PCA ($k{=}1$) & 84.0 & \textbf{69.8} & 52.0 & 30.4 & 13.8 & 3.3 & 54.2 & \textbf{39.5} & 25.7 & 21.4 & 7.7 & 1.6 \\
CE-PC & 79.4 & 66.9 & 49.7 & 30.6 & 12.9 & 3.6 & 46.9 & 35.6 & 22.3 & 19.7 & 7.4 & 1.7 \\
\bottomrule
\end{tabular}
\end{table*}

Table~\ref{tab:main} compares all maps with ResNet-50. Grad-CAM has the highest pointing accuracy (85.8\% on VOC,
57.8\% on COCO). The class-agnostic maps have the lowest pointing accuracy (EigenCAM 66.8\% and 34.4\%, HayCAMJ 70.6\% and
36.6\%). Weighting the activations by the class gradient before extracting a single component (GW-PCA, $k{=}1$) raises
pointing accuracy over HayCAMJ by 6.0--13.4 points on VOC and 6.7--17.6 on COCO across the four backbones. The energy
metric orders the maps differently: HayCAMJ has a higher energy share than Grad-CAM on VOC (62.6\% vs.\ 55.4\%) despite
its lower pointing accuracy. Section~\ref{sec:centering} shows that this is largely an effect of centering. On box-based
metrics the two gradient-based baselines are best: Grad-CAM++ on both box metrics on VOC and on mIoU on COCO, and
Grad-CAM on MaxBoxAccV2 on COCO. The insertion and deletion scores differ little between maps; their bootstrap
half-widths (up to 2.6 and 0.9 points on VOC, 1.9 and 0.5 on COCO) are comparable to most of the differences, so we do not
rank the maps on these metrics. Results for the other backbones are in Appendix~\ref{app:backbones} and lead to the same
conclusions.

\subsection{Centering trades box accuracy for concentration}
\label{sec:centering}

\begin{table}[t]
\centering
\footnotesize
\caption{Effect of removing the constant term $\boldsymbol{\alpha}^{\top}\boldsymbol{\mu}$ from Grad-CAM before the ReLU (Grad-CAM $\rightarrow$ centered Grad-CAM), all object sizes, values in \%.}
\label{tab:centering}
\setlength{\tabcolsep}{4pt}
\begin{tabular}{llcccc}
\toprule
Dataset & Backbone & $\Delta$Pointing & Energy & MaxBoxAccV2 & mIoU@0.5 \\
\midrule
VOC 2007 & ResNet-18 & +0.0 & 55.2 $\rightarrow$ 69.6 & 52.1 $\rightarrow$ 49.2 & 42.0 $\rightarrow$ 30.9 \\
 & ResNet-34 & +0.0 & 55.0 $\rightarrow$ 70.4 & 55.0 $\rightarrow$ 51.8 & 46.5 $\rightarrow$ 33.7 \\
 & ResNet-50 & +0.0 & 55.4 $\rightarrow$ 69.3 & 53.6 $\rightarrow$ 50.9 & 42.4 $\rightarrow$ 29.7 \\
 & MobileNetV2 & +0.0 & 55.2 $\rightarrow$ 69.5 & 53.9 $\rightarrow$ 50.7 & 42.7 $\rightarrow$ 30.6 \\
\midrule
COCO 2017 & ResNet-18 & +0.0 & 29.9 $\rightarrow$ 38.9 & 25.5 $\rightarrow$ 23.8 & 25.8 $\rightarrow$ 21.6 \\
 & ResNet-34 & +0.0 & 30.0 $\rightarrow$ 39.8 & 27.9 $\rightarrow$ 25.7 & 27.9 $\rightarrow$ 23.4 \\
 & ResNet-50 & +0.0 & 30.4 $\rightarrow$ 39.6 & 26.6 $\rightarrow$ 24.9 & 26.3 $\rightarrow$ 22.0 \\
 & MobileNetV2 & +0.0 & 29.9 $\rightarrow$ 39.0 & 26.9 $\rightarrow$ 25.0 & 26.6 $\rightarrow$ 21.9 \\
\bottomrule
\end{tabular}
\end{table}

Table~\ref{tab:centering} isolates centering by comparing Grad-CAM with and without its constant term. As predicted in
Section~\ref{sec:decomp}, pointing accuracy is unchanged to one decimal: the uncentered map is degenerate
($\max_n g_n \le 0$) for at most one VOC and eight COCO pairs per backbone. The energy share rises by 13.9--15.4 points
on VOC and 8.9--9.8 on COCO, while MaxBoxAccV2 falls by 2.7--3.2 and 1.7--2.2 points and the mean IoU at $\tau=0.5$ falls
by 11.1--12.7 and 4.2--4.7 points. Per pair, centering raises the energy share for 95.3--96.7\% of VOC and 82.8--86.1\% of
COCO pairs, which indicates that the $b>0$ regime of Section~\ref{sec:decomp} is the typical one; the remaining pairs,
more frequent on COCO, are consistent with $b<0$, where the effect reverses. A centered and an uncentered map can
therefore rank differently depending on the metric, even when they agree on where the evidence lies. Because PCA-based
maps are centered by construction, part of their energy advantage over uncentered maps such as Grad-CAM or EigenCAM
reflects this threshold rather than the choice of component. The thresholding view also offers one mechanism for the
observation of the concurrent study that the effect of centering on fixed-threshold IoU depends on the
backbone~\cite{concurrent2026pcamaps}: shrinking the boxes helps when the uncentered map over-covers the object and hurts
otherwise.

\subsection{Truncating the expansion does not help in our setting}
\label{sec:selection}

\begin{table}[t]
\centering
\footnotesize
\caption{Truncating Grad-CAM's component expansion by class energy (ResNet-50, all sizes, \%). Centered Grad-CAM equals the full expansion; CE-$\tau$ keeps the fewest components that carry a fraction $\tau$ of the class energy; CE-PC keeps one.}
\label{tab:selection}
\setlength{\tabcolsep}{4pt}
\begin{tabular}{lcccccc}
\toprule
 & \multicolumn{3}{c}{VOC 2007} & \multicolumn{3}{c}{COCO 2017} \\
\cmidrule(lr){2-4}\cmidrule(lr){5-7}
Variant & Point. & Energy & MBA-V2 & Point. & Energy & MBA-V2 \\
\midrule
Grad-CAM & 85.8 & 55.4 & 53.6 & 57.8 & 30.4 & 26.6 \\
Grad-CAM, centered & 85.8 & 69.3 & 50.9 & 57.8 & 39.6 & 24.9 \\
CE-$\tau$ ($\tau{=}0.9$) & 85.0 & 69.7 & 51.7 & 56.2 & 39.6 & 25.1 \\
CE-$\tau$ ($\tau{=}0.5$) & 81.1 & 67.9 & 50.6 & 50.0 & 37.0 & 23.4 \\
CE-PC & 79.4 & 66.9 & 49.7 & 46.9 & 35.6 & 22.3 \\
\bottomrule
\end{tabular}
\end{table}

If some principal components carried only noise, dropping them from Equation~\eqref{eq:decomp} could sharpen the map.
Table~\ref{tab:selection} tests this. Keeping the terms that carry 90\% of the class energy (CE-$\tau$, $\tau=0.9$)
matches centered Grad-CAM; keeping 50\% or a single term (CE-PC) lowers pointing and box accuracy. We also tried keeping
the components above the Marchenko--Pastur noise edge~\cite{marchenko1967distribution}, estimating the noise variance as
the ratio between the median eigenvalue of the data and the median eigenvalue of a pure-noise matrix of the same size.
On ResNet-50 features this retains on average 70.5 (VOC) and 70.2 (COCO) of the 195 non-trivial components, which carry
99.7\% and 99.3\% of the class energy, and the resulting map is within 0.3 points of centered Grad-CAM on every metric and
backbone. In our setting, the full relevance-weighted sum is hard to improve on by selecting components.

\subsection{Small objects}
\label{sec:small}

\begin{table}[t]
\centering
\small
\caption{COCO 2017 results by object size (ResNet-50). Number of pairs per bin in parentheses.}
\label{tab:size}
\setlength{\tabcolsep}{4pt}
\begin{tabular}{lcccccc}
\toprule
 & \multicolumn{3}{c}{Pointing (\%)} & \multicolumn{3}{c}{MaxBoxAccV2 (\%)} \\
\cmidrule(lr){2-4}\cmidrule(lr){5-7}
Method & S (602) & M (1331) & L (2937) & S & M & L \\
\midrule
Grad-CAM & \textbf{4.7} & \textbf{31.9} & \textbf{80.4} & 1.1 & \textbf{13.6} & \textbf{42.9} \\
Grad-CAM++ & 3.8 & 26.5 & 76.2 & 0.7 & 11.9 & 41.2 \\
EigenCAM & 1.8 & 10.8 & 51.8 & 0.1 & 5.1 & 30.0 \\
HayCAMJ & 1.7 & 12.5 & 54.7 & 0.3 & 5.8 & 30.4 \\
GW-PCA ($k{=}5$) & 2.8 & 27.9 & 75.8 & 0.6 & 12.2 & 36.2 \\
GW-PCA ($k{=}1$) & \textbf{4.7} & 26.7 & 76.8 & \textbf{1.2} & 11.7 & 42.0 \\
CE-PC & 1.8 & 19.4 & 68.6 & 0.4 & 9.2 & 36.5 \\
\bottomrule
\end{tabular}
\end{table}

Table~\ref{tab:size} breaks COCO results down by object size. For objects smaller than $32^2$ pixels no map exceeds 4.7\%
pointing accuracy or 1.2\% MaxBoxAccV2. After resizing a typical COCO image to $448\times448$, such an object covers at
most about one cell of the $14\times14$ grid (each cell spans $32\times32$ pixels of the resized image), so the limit is
the resolution of the feature map rather than the choice of map. This setting differs from the one in which HayCAMJ was
introduced, which used classifiers trained for the task and its own pre-processing for small
objects~\cite{ornek2024haycamj}; our results therefore do not speak to that setting. VOC contains only 36 small-object
pairs under our selection, too few for a reliable breakdown.

\subsection{Qualitative examples}

\begin{figure}[t]
  \centering
  \includegraphics[width=\linewidth]{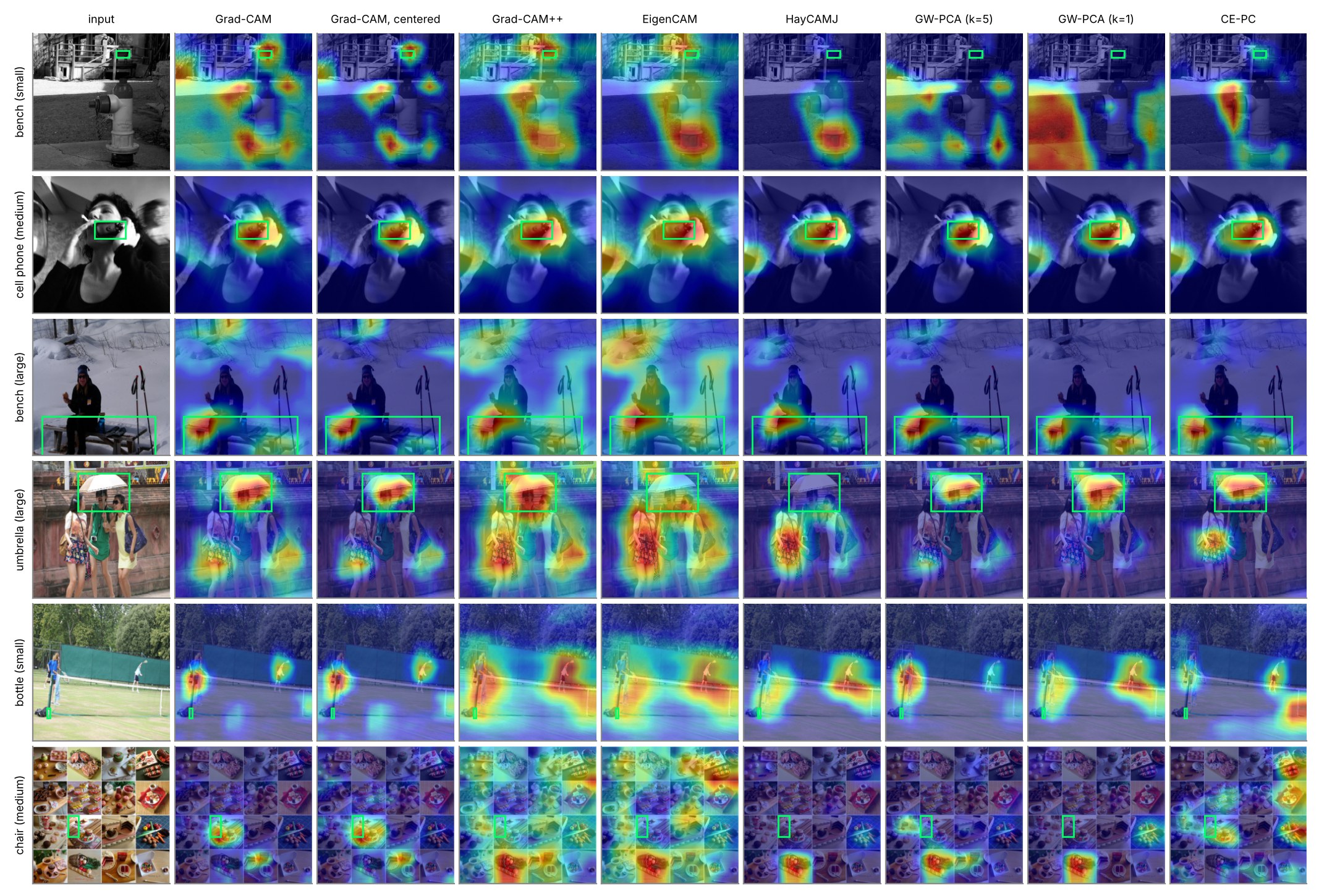}
  \caption{COCO pairs drawn at random within size bins (two small, two medium and two large; not selected for
  illustration), ResNet-50. Green: ground-truth box of the target class named on the left. In the \emph{umbrella} example
  the dominant component follows the people, while the gradient-weighted maps follow the umbrella. In the
  \emph{bottle (small)} example, no map finds the object.}
  \label{fig:qual}
\end{figure}

Figure~\ref{fig:qual} shows COCO pairs drawn at random within size bins; a VOC counterpart is in
Appendix~\ref{app:qual}. The examples illustrate the two regimes of Section~\ref{sec:decomp}. When the target is the main
structure in the image (\emph{cell phone}), all maps agree. When another structure dominates (\emph{umbrella}, where
people occupy most of the image), the class-agnostic maps follow the dominant structure, and the gradient-weighted maps
follow the class. Comparing the second and third columns shows the effect of centering on Grad-CAM: the same peak, with
the below-mean region removed.

\section{Discussion}
\label{sec:discussion}

\paragraph{A perspective on class-agnostic maps.}
Our results do not rank one family above the other in general. They indicate \emph{when} the dominant component is a
good proxy for the class: when the object of interest is the main source of variation in the feature map. HayCAM and
HayCAM+ were developed and evaluated on face-mask images~\cite{ornek2022haycam,ornek2024haycamplus}, where a single object
of interest typically dominates the scene; the analysis above predicts high alignment in such settings. In cluttered
scenes with several objects, or when the classifier does not recognize the target, a class-agnostic map is better read as
a summary of what dominates the feature map than as evidence for a particular class.

\paragraph{What $\rho^2$ measures.}
The quantity $\rho^2$ of Corollary~\ref{cor:corr} makes this distinction measurable for any image whenever a class gradient
is available. It measures agreement with the pre-ReLU Grad-CAM map, not localization quality: a high $\rho^2$ means that
the dominant component carries the class-relevant variation as Grad-CAM sees it, which is informative about the object
only to the extent that Grad-CAM itself is. It is also insensitive to the sign of the component (Remark~\ref{rem:sign}).

\paragraph{Recommendations.}
When comparing activation maps we suggest (i) reporting whether a map is centered before the ReLU, since centering alone
shifts energy- and box-based metrics in opposite directions; (ii) reporting several metrics, including one that is
insensitive to centering such as pointing; and (iii) for class-agnostic maps, reporting the share of aligned pairs or the
distribution of $\rho^2$, together with the rate at which the sign convention agrees with the class gradient.

\paragraph{Limitations.}
Our evaluation is ground-truth-known and relies on our mapping from VOC and COCO classes to ImageNet label sets. With this
mapping, the ResNet-50 top-1 prediction falls inside the target set for only 21.8\% of COCO pairs, so the maps often
explain a class score rather than a correct prediction; Table~\ref{tab:top1} shows that our main conclusion holds in both
groups, but the absolute alignment rates depend on recognition. We select pairs with exactly one instance of the target
class, and classes without an ImageNet counterpart are not used as targets: this excludes \emph{person}, which remains
present in many images as a potential distractor, and leaves 48 of the 80 COCO classes. These choices affect the
dataset-level rates reported here. We study four CNNs at a single layer and input resolution and do not cover vision
transformers. All methods are our implementations under a common protocol; in particular, GW-PCA ($k{=}5$) is not the
original HayCAM, and the sign convention we use for HayCAMJ may differ from the original implementation. The two-source
model of Proposition~\ref{prop:twosource} is an idealization that ignores noise, non-linearities and correlated sources.

\section{Conclusion}
\label{sec:conclusion}

The pre-ReLU Grad-CAM map is a relevance-weighted sum of the same principal components that class-agnostic maps use.
Seen this way, the question of whether a class-agnostic map finds the object becomes a question of alignment between
variance and relevance, and it can be measured directly. On VOC and COCO with four frozen CNNs, alignment accounts for a
large part of the per-image success of HayCAMJ, also among correctly recognized pairs; sign orientation plays a smaller
role; and centering explains a large part of the differences between maps on energy-based metrics. We hope that this
perspective helps to interpret both families of maps and to compare them on equal terms.

\bibliographystyle{unsrtnat}
\bibliography{refs}

@inproceedings{zhou2016cam,
  author    = {Zhou, Bolei and Khosla, Aditya and Lapedriza, Agata and Oliva, Aude and Torralba, Antonio},
  title     = {Learning Deep Features for Discriminative Localization},
  booktitle = {Proceedings of the IEEE Conference on Computer Vision and Pattern Recognition (CVPR)},
  pages     = {2921--2929},
  year      = {2016}
}

@inproceedings{selvaraju2017gradcam,
  author    = {Selvaraju, Ramprasaath R. and Cogswell, Michael and Das, Abhishek and Vedantam, Ramakrishna and Parikh, Devi and Batra, Dhruv},
  title     = {Grad-{CAM}: Visual Explanations from Deep Networks via Gradient-Based Localization},
  booktitle = {Proceedings of the IEEE International Conference on Computer Vision (ICCV)},
  pages     = {618--626},
  year      = {2017}
}

@inproceedings{chattopadhay2018gradcampp,
  author    = {Chattopadhay, Aditya and Sarkar, Anirban and Howlader, Prantik and Balasubramanian, Vineeth N.},
  title     = {Grad-{CAM}++: Generalized Gradient-Based Visual Explanations for Deep Convolutional Networks},
  booktitle = {IEEE Winter Conference on Applications of Computer Vision (WACV)},
  pages     = {839--847},
  year      = {2018}
}

@inproceedings{wang2020scorecam,
  author    = {Wang, Haofan and Wang, Zifan and Du, Mengnan and Yang, Fan and Zhang, Zijian and Ding, Sirui and Mardziel, Piotr and Hu, Xia},
  title     = {Score-{CAM}: Score-Weighted Visual Explanations for Convolutional Neural Networks},
  booktitle = {Proceedings of the IEEE/CVF Conference on Computer Vision and Pattern Recognition Workshops (CVPRW)},
  pages     = {111--119},
  year      = {2020}
}

@inproceedings{muhammad2020eigencam,
  author    = {Muhammad, Mohammed Bany and Yeasin, Mohammed},
  title     = {Eigen-{CAM}: Class Activation Map using Principal Components},
  booktitle = {International Joint Conference on Neural Networks (IJCNN)},
  pages     = {1--7},
  year      = {2020},
  note      = {arXiv:2008.00299}
}

@article{ornek2022haycam,
  author  = {Ornek, Ahmet H. and Ceylan, Murat},
  title   = {{HayCAM}: A Novel Visual Explanation for Deep Convolutional Neural Networks},
  journal = {Traitement du Signal},
  volume  = {39},
  number  = {5},
  year    = {2022},
  doi     = {10.18280/ts.390529}
}

@article{ornek2024haycamplus,
  author  = {Ornek, Ahmet Haydar and Ceylan, Murat},
  title   = {Improving Explainability in {CNN}-Based Classification of Mask Images with {HayCAM}+: An Enhanced Visual Explanation Technique},
  journal = {Traitement du Signal},
  volume  = {41},
  number  = {1},
  year    = {2024},
  doi     = {10.18280/ts.410105}
}

@article{ornek2024haycamj,
  author  = {Ornek, Ahmet Haydar and Ceylan, Murat},
  title   = {{HayCAMJ}: A New Method to Uncover the Importance of Main Filter for Small Objects in Explainable Artificial Intelligence},
  journal = {Neural Computing and Applications},
  volume  = {36},
  number  = {18},
  pages   = {10791--10798},
  year    = {2024},
  doi     = {10.1007/s00521-024-09640-y}
}

@article{ornek2024scales,
  author  = {Ornek, Ahmet and Ceylan, Murat},
  title   = {{HayCAM} vs {EigenCAM} for Weakly-Supervised Object Detection Across Varying Scales},
  journal = {Kahramanmaras Sutcu Imam University Journal of Engineering Sciences},
  year    = {2024},
  doi     = {10.17780/ksujes.1430479}
}

@inproceedings{karmani2024kpcacam,
  author    = {Karmani, Sachin and Sivakaran, Thanushon and Prasad, Gaurav and Ali, Mehmet and Yang, Wenbo and Tang, Sheyang},
  title     = {{KPCA-CAM}: Visual Explainability of Deep Computer Vision Models using Kernel {PCA}},
  booktitle = {IEEE 26th International Workshop on Multimedia Signal Processing (MMSP)},
  year      = {2024},
  note      = {arXiv:2410.00267}
}

@inproceedings{safavigerdini2025gfrcam,
  author    = {Safavigerdini, Kaveh and Yaghooti, Bahram and Zareei Shams Abadi, Amir Erfan and Palaniappan, Kannappan},
  title     = {{GFR-CAM}: {Gram-Schmidt} Feature Reduction for Hierarchical Class Activation Maps},
  booktitle = {Proceedings of the IEEE/CVF International Conference on Computer Vision (ICCV) Workshops},
  pages     = {744--753},
  year      = {2025},
  doi       = {10.1109/ICCVW69036.2025.00082}
}

@article{yang2024decomcam,
  author  = {Yang, Yuguang and Guo, Runtang and Wu, Sheng and Wang, Yimi and Yang, Linlin and Fan, Bo and Zhong, Jilong and Zhang, Juan and Zhang, Baochang},
  title   = {{DecomCAM}: Advancing Beyond Saliency Maps through Decomposition and Integration},
  journal = {Neurocomputing},
  pages   = {127826},
  year    = {2024},
  doi     = {10.1016/j.neucom.2024.127826}
}

@inproceedings{thota2024svdgradcam,
  author    = {Thota, Gokaramaiah and Nagaraju, K. and Korra, Sathya Babu},
  title     = {{SVD-Grad-CAM}: Singular Value Decomposition Filtered Gradient Weighted Class Activation Map},
  booktitle = {Pattern Recognition: 27th International Conference, ICPR 2024, Proceedings, Part XII},
  publisher = {Springer},
  pages     = {90--105},
  year      = {2024},
  doi       = {10.1007/978-3-031-78198-8_7}
}

@misc{gildenblat2021pytorchgradcam,
  author       = {Gildenblat, Jacob and contributors},
  title        = {{PyTorch} Library for {CAM} Methods},
  year         = {2021},
  howpublished = {\url{https://github.com/jacobgil/pytorch-grad-cam}}
}

@misc{concurrent2026pcamaps,
  author       = {Yetkin, Ahmet Emin and Ornek, Ahmet Haydar and Ceylan, Murat},
  title        = {One Map, Many Recipes: Configuration Dependence in Training-Free {PCA} Localization},
  year         = {2026},
  howpublished = {arXiv preprint arXiv:2612.25879}
}

@inproceedings{choe2020wsol,
  author    = {Choe, Junsuk and Oh, Seong Joon and Lee, Seungho and Chun, Sanghyuk and Akata, Zeynep and Shim, Hyunjung},
  title     = {Evaluating Weakly Supervised Object Localization Methods Right},
  booktitle = {Proceedings of the IEEE/CVF Conference on Computer Vision and Pattern Recognition (CVPR)},
  year      = {2020},
  note      = {arXiv:2001.07437}
}

@article{choe2023wsol,
  author  = {Choe, Junsuk and Oh, Seong Joon and Chun, Sanghyuk and Lee, Seungho and Akata, Zeynep and Shim, Hyunjung},
  title   = {Evaluation for Weakly Supervised Object Localization: Protocol, Metrics, and Datasets},
  journal = {IEEE Transactions on Pattern Analysis and Machine Intelligence},
  volume  = {45},
  number  = {2},
  pages   = {1732--1748},
  year    = {2023},
  doi     = {10.1109/TPAMI.2022.3169881}
}

@article{zhang2018excitation,
  author  = {Zhang, Jianming and Bargal, Sarah Adel and Lin, Zhe and Brandt, Jonathan and Shen, Xiaohui and Sclaroff, Stan},
  title   = {Top-Down Neural Attention by Excitation Backprop},
  journal = {International Journal of Computer Vision},
  volume  = {126},
  number  = {10},
  pages   = {1084--1102},
  year    = {2018}
}

@inproceedings{petsiuk2018rise,
  author    = {Petsiuk, Vitali and Das, Abir and Saenko, Kate},
  title     = {{RISE}: Randomized Input Sampling for Explanation of Black-box Models},
  booktitle = {Proceedings of the British Machine Vision Conference (BMVC)},
  year      = {2018}
}

@inproceedings{adebayo2018sanity,
  author    = {Adebayo, Julius and Gilmer, Justin and Muelly, Michael and Goodfellow, Ian and Hardt, Moritz and Kim, Been},
  title     = {Sanity Checks for Saliency Maps},
  booktitle = {Advances in Neural Information Processing Systems (NeurIPS)},
  year      = {2018}
}

@article{marchenko1967distribution,
  author  = {Marchenko, Vladimir A. and Pastur, Leonid A.},
  title   = {Distribution of Eigenvalues for Some Sets of Random Matrices},
  journal = {Mathematics of the USSR-Sbornik},
  volume  = {1},
  number  = {4},
  pages   = {457--483},
  year    = {1967}
}

@article{everingham2010voc,
  author  = {Everingham, Mark and Van Gool, Luc and Williams, Christopher K. I. and Winn, John and Zisserman, Andrew},
  title   = {The {PASCAL} Visual Object Classes ({VOC}) Challenge},
  journal = {International Journal of Computer Vision},
  volume  = {88},
  number  = {2},
  pages   = {303--338},
  year    = {2010}
}

@inproceedings{lin2014coco,
  author    = {Lin, Tsung-Yi and Maire, Michael and Belongie, Serge and Hays, James and Perona, Pietro and Ramanan, Deva and Doll{\'a}r, Piotr and Zitnick, C. Lawrence},
  title     = {Microsoft {COCO}: Common Objects in Context},
  booktitle = {European Conference on Computer Vision (ECCV)},
  pages     = {740--755},
  year      = {2014}
}

@article{russakovsky2015imagenet,
  author  = {Russakovsky, Olga and Deng, Jia and Su, Hao and Krause, Jonathan and Satheesh, Sanjeev and Ma, Sean and Huang, Zhiheng and Karpathy, Andrej and Khosla, Aditya and Bernstein, Michael and Berg, Alexander C. and Fei-Fei, Li},
  title   = {{ImageNet} Large Scale Visual Recognition Challenge},
  journal = {International Journal of Computer Vision},
  volume  = {115},
  number  = {3},
  pages   = {211--252},
  year    = {2015}
}

@inproceedings{he2016resnet,
  author    = {He, Kaiming and Zhang, Xiangyu and Ren, Shaoqing and Sun, Jian},
  title     = {Deep Residual Learning for Image Recognition},
  booktitle = {Proceedings of the IEEE Conference on Computer Vision and Pattern Recognition (CVPR)},
  pages     = {770--778},
  year      = {2016}
}

@inproceedings{sandler2018mobilenetv2,
  author    = {Sandler, Mark and Howard, Andrew and Zhu, Menglong and Zhmoginov, Andrey and Chen, Liang-Chieh},
  title     = {{MobileNetV2}: Inverted Residuals and Linear Bottlenecks},
  booktitle = {Proceedings of the IEEE Conference on Computer Vision and Pattern Recognition (CVPR)},
  pages     = {4510--4520},
  year      = {2018}
}

@inproceedings{paszke2019pytorch,
  author    = {Paszke, Adam and Gross, Sam and Massa, Francisco and Lerer, Adam and Bradbury, James and Chanan, Gregory and Killeen, Trevor and Lin, Zeming and Gimelshein, Natalia and Antiga, Luca and Desmaison, Alban and K{\"o}pf, Andreas and Yang, Edward and DeVito, Zachary and Raison, Martin and Tejani, Alykhan and Chilamkurthy, Sasank and Steiner, Benoit and Fang, Lu and Bai, Junjie and Chintala, Soumith},
  title     = {{PyTorch}: An Imperative Style, High-Performance Deep Learning Library},
  booktitle = {Advances in Neural Information Processing Systems (NeurIPS)},
  year      = {2019}
}

\appendix
\section{Results across backbones}
\label{app:backbones}
\begin{table*}[t]
\centering
\footnotesize
\caption{Pointing accuracy and MaxBoxAccV2 across backbones, all object sizes, \%.}
\label{tab:backbones}
\setlength{\tabcolsep}{4pt}
\begin{tabular}{lcccccccc}
\toprule
 & \multicolumn{4}{c}{VOC 2007} & \multicolumn{4}{c}{COCO 2017} \\
\cmidrule(lr){2-5}\cmidrule(lr){6-9}
Method & R18 & R34 & R50 & MBv2 & R18 & R34 & R50 & MBv2 \\
\midrule
\multicolumn{9}{l}{\emph{Pointing accuracy}} \\
Grad-CAM & 86.5 & 88.6 & 85.8 & 83.4 & 54.7 & 58.8 & 57.8 & 52.5 \\
Grad-CAM++ & 84.5 & 86.1 & 83.1 & 81.0 & 51.0 & 54.3 & 53.7 & 46.3 \\
EigenCAM & 71.8 & 72.3 & 66.8 & 72.7 & 37.2 & 37.4 & 34.4 & 36.7 \\
HayCAMJ & 74.8 & 74.4 & 70.6 & 74.2 & 38.5 & 39.0 & 36.6 & 37.1 \\
GW-PCA ($k{=}5$) & 83.3 & 84.9 & 81.4 & 78.0 & 52.2 & 54.0 & 53.7 & 48.1 \\
GW-PCA ($k{=}1$) & 84.7 & 85.7 & 84.0 & 80.2 & 50.5 & 52.9 & 54.2 & 43.8 \\
CE-PC & 82.1 & 82.5 & 79.4 & 80.8 & 47.7 & 49.1 & 46.9 & 46.8 \\
\midrule
\multicolumn{9}{l}{\emph{MaxBoxAccV2}} \\
Grad-CAM & 52.1 & 55.0 & 53.6 & 53.9 & 25.5 & 27.9 & 26.6 & 26.9 \\
Grad-CAM++ & 52.1 & 54.7 & 53.9 & 52.6 & 24.4 & 26.3 & 25.6 & 25.0 \\
EigenCAM & 46.1 & 47.1 & 44.8 & 47.5 & 18.3 & 18.9 & 18.1 & 19.6 \\
HayCAMJ & 44.7 & 45.9 & 45.8 & 44.8 & 18.0 & 18.7 & 18.4 & 18.6 \\
GW-PCA ($k{=}5$) & 43.0 & 45.7 & 45.3 & 43.6 & 21.1 & 22.4 & 22.1 & 21.8 \\
GW-PCA ($k{=}1$) & 50.6 & 52.4 & 52.0 & 49.3 & 23.6 & 25.1 & 25.7 & 22.9 \\
CE-PC & 47.2 & 49.0 & 49.7 & 48.1 & 21.3 & 22.4 & 22.3 & 22.4 \\
\bottomrule
\end{tabular}
\end{table*}

Table~\ref{tab:backbones} reports pointing accuracy and MaxBoxAccV2 for all four backbones. The ordering of the maps is
stable across backbones.

\section{Bootstrap intervals}
\label{app:ci}
\begin{table*}[t]
\centering
\scriptsize
\caption{Half-widths (percentage points) of the 95\% bootstrap intervals for Table~\ref{tab:main} (500 resamples over pairs; insertion/deletion over the size-stratified faithfulness subset).}
\label{tab:ci}
\setlength{\tabcolsep}{2.0pt}
\begin{tabular}{lcccccccccccc}
\toprule
 & \multicolumn{6}{c}{VOC 2007} & \multicolumn{6}{c}{COCO 2017} \\
\cmidrule(lr){2-7}\cmidrule(lr){8-13}
Method & Point. & Energy & MBA-V2 & mIoU & Ins. & Del. & Point. & Energy & MBA-V2 & mIoU & Ins. & Del. \\
\midrule
Grad-CAM & 1.2 & 0.9 & 1.2 & 0.8 & 2.6 & 0.8 & 1.4 & 0.9 & 1.0 & 0.7 & 1.9 & 0.4 \\
Grad-CAM++ & 1.3 & 0.9 & 1.2 & 0.9 & 2.4 & 0.8 & 1.5 & 0.8 & 1.0 & 0.7 & 1.7 & 0.4 \\
EigenCAM & 1.6 & 1.0 & 1.3 & 0.9 & 2.2 & 0.8 & 1.3 & 0.8 & 0.9 & 0.7 & 1.7 & 0.5 \\
HayCAMJ & 1.4 & 1.1 & 1.3 & 0.7 & 2.2 & 0.9 & 1.3 & 1.0 & 1.0 & 0.6 & 1.6 & 0.4 \\
GW-PCA ($k{=}5$) & 1.3 & 1.0 & 1.1 & 0.7 & 2.2 & 0.8 & 1.4 & 1.0 & 0.9 & 0.6 & 1.7 & 0.5 \\
GW-PCA ($k{=}1$) & 1.2 & 1.0 & 1.2 & 0.7 & 2.3 & 0.8 & 1.4 & 1.1 & 1.1 & 0.7 & 1.9 & 0.4 \\
CE-PC & 1.4 & 1.0 & 1.3 & 0.8 & 2.3 & 0.8 & 1.5 & 1.0 & 1.0 & 0.7 & 1.7 & 0.4 \\
\bottomrule
\end{tabular}
\end{table*}

Table~\ref{tab:ci} gives the half-widths of the 95\% bootstrap intervals for every entry of Table~\ref{tab:main}.

\section{Reproducibility details}
\label{app:repro}

\paragraph{Synthetic generator.}
Images are $224\times224$; masks are average-pooled by a factor of 16. Each ellipse has an aspect ratio drawn uniformly
from $[0.5, 2]$, axes aligned with the image, semi-axes set by the requested area and clipped to the image, and a centre
drawn uniformly such that the ellipse fits in the image. The distractor is redrawn (up to 50 times) until less than 20\%
of its own area overlaps the target, so the two masks can partially overlap and their pooled profiles are in general weakly
correlated. Target channels have gains $g_t\,U(0.5,1.5)$ and distractor channels $g_d\,U(0.5,1.5)$; all 512 channels
receive i.i.d.\ Gaussian noise with $\sigma=0.3$, and a ReLU is applied. The class gradient weights are drawn as
$U(0.5,1.0)$ for the 64 target channels, $\mathcal{N}(-0.1, 0.2^2)$ for the 64 distractor channels, and
$\mathcal{N}(0, 0.15^2)$ and $\mathcal{N}(0, 0.1^2)$ for the remaining channels. The generator also supports channels
driven by smooth background fields; they are disabled for all results reported here. The phase diagram uses target areas
$\{0.4, 0.65, 1.04, 1.69, 2.73, 4.4, 7.11, 11.49, 18.57, 30\}\%$ of the image, $g_d \in \{0, 0.25, \dots, 2\}$ and 40
samples per cell. The theoretical boundary is $g_d^\ast = g_t\sqrt{\operatorname{var}(\mathbf{m}_t)/\operatorname{var}(\mathbf{m}_d)}$,
with variances of the pooled masks averaged over 40 random draws.

\paragraph{Implementation.}
PCA is computed through the eigendecomposition of the $N\times N$ Gram matrix of the centered activations, which gives the
same components as a thin SVD. Components whose singular value is below $10^{-6}$ times the largest are discarded. All
maps are computed in single precision from activations and gradients of the last convolutional block; the class gradient
is taken with respect to the log-sum-exp score of the class's label set.

\section{Class mapping}
\label{app:mapping}
{\small
\begin{longtable}{p{0.17\linewidth}cp{0.68\linewidth}}
\caption{Mapping from evaluated VOC (V) and COCO (C) classes to ImageNet-1k labels (torchvision category names). COCO names are converted to VOC names where both exist (airplane$\to$aeroplane, motorcycle$\to$motorbike, couch$\to$sofa, tv$\to$tvmonitor, dining table$\to$diningtable, potted plant$\to$pottedplant).}\label{tab:mapping}\\
\toprule
Class & Set & ImageNet-1k labels \\
\midrule
\endfirsthead
\toprule
Class & Set & ImageNet-1k labels \\
\midrule
\endhead
aeroplane & VC & airliner, warplane \\
backpack & C & backpack \\
banana & C & banana \\
bear & C & brown bear, American black bear, ice bear, sloth bear \\
bench & C & park bench \\
bicycle & VC & mountain bike, bicycle-built-for-two \\
bird & VC & ImageNet indices 7--24, 80--100, 127--146 (bird classes) \\
boat & VC & canoe, speedboat, lifeboat, fireboat, gondola, yawl, catamaran, trimaran, container ship, liner, schooner, pirate \\
bottle & VC & beer bottle, wine bottle, water bottle, pop bottle, pill bottle \\
broccoli & C & broccoli \\
bus & VC & school bus, trolleybus, minibus \\
car & VC & sports car, convertible, cab, jeep, limousine, minivan, Model T, racer, beach wagon, ambulance, police van \\
cat & VC & tabby, tiger cat, Persian cat, Siamese cat, Egyptian cat \\
cell phone & C & cellular telephone \\
chair & VC & barber chair, folding chair, rocking chair, throne \\
clock & C & wall clock, analog clock, digital clock \\
cow & VC & ox \\
cup & C & coffee mug, cup \\
diningtable & VC & dining table \\
dog & VC & ImageNet indices 151--268 (dog breeds) \\
elephant & C & African elephant, Indian elephant, tusker \\
hair drier & C & hand blower \\
horse & VC & sorrel \\
keyboard & C & computer keyboard \\
laptop & C & laptop, notebook \\
microwave & C & microwave \\
motorbike & VC & moped, motor scooter \\
mouse & C & mouse \\
orange & C & orange \\
parking meter & C & parking meter \\
pizza & C & pizza \\
pottedplant & VC & pot \\
refrigerator & C & refrigerator \\
remote & C & remote control \\
sheep & VC & ram \\
sink & C & washbasin \\
skis & C & ski \\
sofa & VC & studio couch \\
sports ball & C & soccer ball, tennis ball, basketball, volleyball, golf ball, ping-pong ball, rugby ball, baseball \\
teddy bear & C & teddy \\
toaster & C & toaster \\
toilet & C & toilet seat \\
traffic light & C & traffic light \\
train & VC & passenger car, electric locomotive, steam locomotive, bullet train, streetcar, freight car \\
tvmonitor & VC & television, monitor, screen \\
umbrella & C & umbrella \\
vase & C & vase \\
zebra & C & zebra \\
\bottomrule
\end{longtable}

}

\section{Qualitative examples on VOC 2007}
\label{app:qual}
\begin{center}
  \includegraphics[width=\linewidth]{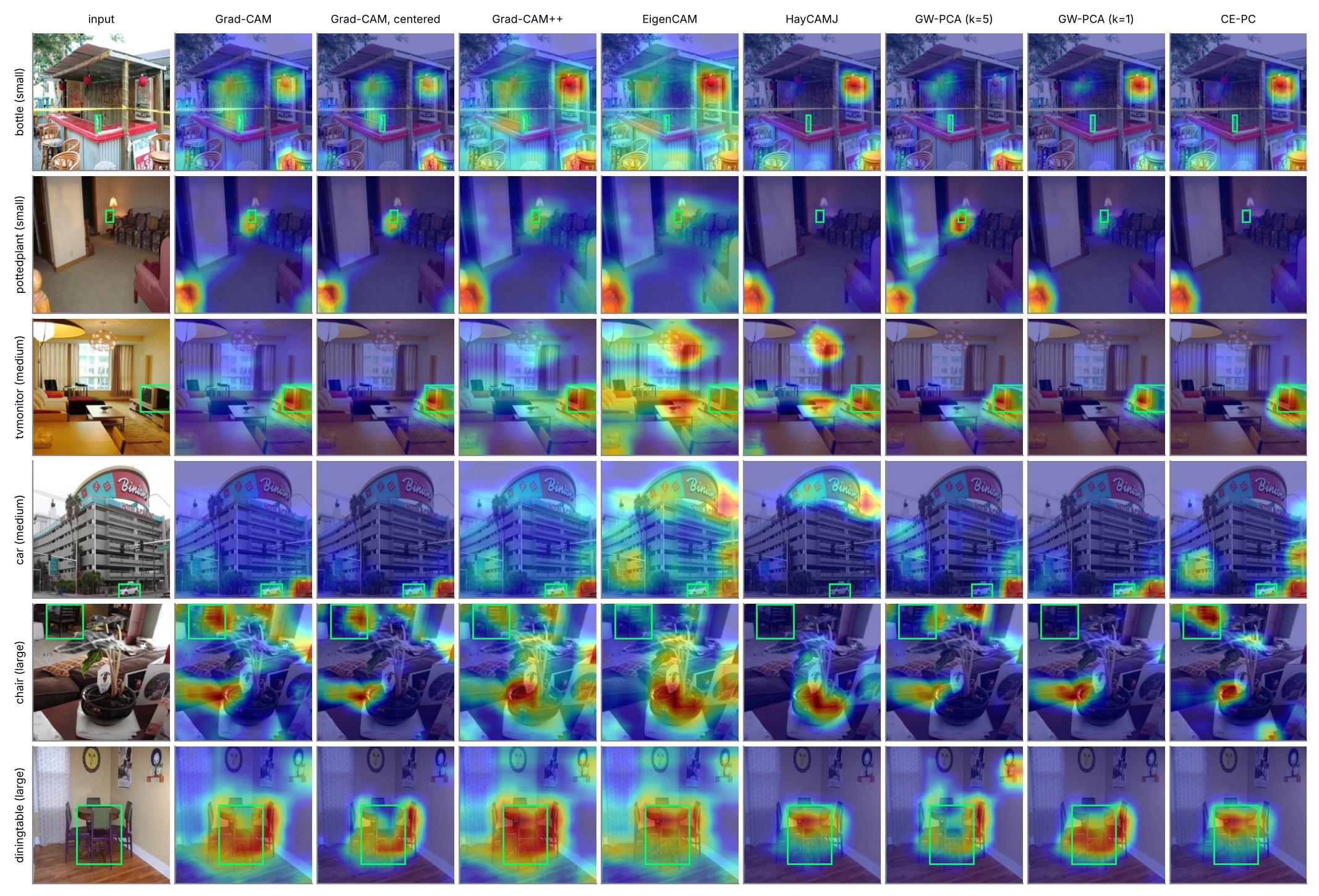}
  \captionof{figure}{VOC 2007 pairs drawn at random within size bins (not selected for illustration), ResNet-50.}
  \label{fig:qual_voc}
\end{center}

\end{document}